\pdfoutput=1
\documentclass[conference]{IEEEtran}
\ifdefined\pdfinfoomitdate\pdfinfoomitdate=1\fi
\ifdefined\pdftrailerid\pdftrailerid{}\fi
\ifdefined\pdfsuppressptexinfo\pdfsuppressptexinfo=-1\fi
\ifdefined{/Author (Joyjeet Singh) /Title (Compressing a Learned Quadruped Simulator: Accuracy over Long Rollouts and Cost on a CPU)}\fi
\usepackage[T1]{fontenc}
\usepackage{graphicx,amsmath,amssymb,booktabs,cite,xcolor,microtype,url}

\begin{document}
\title{Compressing a Learned Quadruped Simulator: Accuracy over Long Rollouts and Cost on a CPU}
\author{\IEEEauthorblockN{Joyjeet Singh}\IEEEauthorblockA{\textit{Independent Researcher}\\Chandigarh, India\\\texttt{joyjeetsingh1@gmail.com}}}
\maketitle

\begin{abstract}
Robots can learn controllers inside a learned simulator, a network run forward on its own predictions (a rollout).
Compressing it for a robot is usually judged one step ahead, yet a rollout feeds every error back. We compress a
recurrent quadruped dynamics model and score each variant, at horizons up to 368 steps, by the share it
keeps of the model's advantage over predicting no change. Pre-registered tests show that 8-bit dynamic quantization keeps at
least 90\% of that advantage; whether its damage grows with the horizon is not settled. Removing
recurrent units and fine-tuning keeps most of the advantage of an equally fine-tuned full-width model at width 192, on
the first seed and on two more (a pre-registered replication), and is not settled at width 128. Against scratch-trained
narrow models it is not settled at width 192; at width 128 the first seed found scratch better and the replication did
not settle it. On a 2017 laptop CPU (exploratory), the runtime decides whether 8-bit pays: a full-width one-robot step compiled
with TorchScript takes 0.75 times as long as in 32-bit; in eager PyTorch it is
slower. Timing followed an idle check, with the processor cooled before each block.
\end{abstract}


\section{Introduction}\label{sec:intro}
A learned dynamics model, or learned simulator, predicts a robot's next state from its recent states and the motor
commands sent to it. Model-based robot learning runs such a model forward on its own predictions for hundreds of
steps, a \emph{rollout}, to train a controller on imagined motion instead of on the real robot. The Robotic World Model
(RWM)~\cite{li2025rwm} does this for legged robots, and its follow-up does it offline on real hardware~\cite{li2025rwmu}.
Doing the same on the robot, or on a small computer beside it, needs a model that is small and fast on a modest
processor.

Compression makes a trained network cheaper. \emph{Quantization} stores, and may compute, the weights as 8-bit integers
instead of 32-bit floating-point numbers (fp32); \emph{pruning} removes the weights or hidden units that matter least.
Both are usually judged by accuracy on single inputs. A rollout is different: each prediction becomes the next input,
so a small error added by compression can grow with the \emph{horizon}, the number of steps the forecast has run.
One-step accuracy may then say little about whether a compressed simulator is still useful hundreds of steps into an
imagined motion.

We ask how much error compression adds to a recurrent robot simulator at each horizon, and what it buys on a
commodity processor. The horizons that matter are those the method uses: each policy update (one improvement of the controller) in
RWM's released configuration imagines 24 steps~\cite{li2025rwm}, RWM-U imagines rollouts of
100 steps~\cite{li2025rwmu}, and RWM's released code evaluates its model on
trajectories of 400 steps~\cite{li2025rwm}, of which the first
32 are the model's history, leaving 368 predicted steps. We
take recurrent models of RWM's architecture trained in~\cite{singh2026rwmreproduction} for one quadruped and one gait, compress them,
and score every variant at 6 horizons from 1 to 368 steps
on 20 trajectories from episodes the models never trained on. Our contributions are:
\begin{itemize}
\item \emph{Compression against rollout length.} 8-bit and 16-bit quantization and pruning, scored against a
do-nothing forecast at every horizon and step by step. Four questions were pre-registered: their statistics and
decision rules were committed before the data they concern existed.
\item \emph{Pruning, judged fairly.} Narrow pruned models are compared with a full-width model given the same
fine-tuning, and with narrow models trained from scratch, on one seed and in a replication on two more.
\item \emph{Cost on a 2017 dual-core laptop CPU}, in eager PyTorch and compiled with TorchScript: time per step,
throughput up to the 8\,192 robots RWM imagines at once, file size and energy (exploratory).
\end{itemize}
Recent studies quantize visual, forecasting and vision-action world models and judge them by planning success,
forecast error or task success~\cite{fu2026,pavlova2026,zhou2026}; to our knowledge, none of them reports the error that compression adds at
each horizon of a rollout, none prunes, and none measures cost on a CPU. We do all three for a recurrent robot
dynamics model.

\section{Related Work}\label{sec:related}
\textbf{Learned simulators and compounding error.} RWM~\cite{li2025rwm} predicts a legged robot's next state with a
recurrent network and runs it forward for hundreds of steps, and RWM-U~\cite{li2025rwmu} adds the uncertainty estimate
needed to do this offline on real robots. Because each prediction becomes the next input, errors compound with the
horizon. Model-based policy optimization (MBPO)~\cite{janner2019} therefore keeps the model's rollouts short,
branching them from recorded states, and other work trains models for multi-step or long-term
accuracy~\cite{venkatraman2015,talvitie2017,lambert2021}. That work concerns errors from learning; we ask how much error compression adds on top, and when. The models and
the held-out protocol we use come from~\cite{singh2026rwmreproduction}, which reproduced RWM's dynamics model and does not
compress it. Our later audit of RWM~\cite{singh2026audit} summarizes the present study in one section, with the same two figures, and adds the fine-tuning of weight pruning reported in Section~\ref{sec:pruning}.

\textbf{Compressing networks, recurrent ones included.} 8-bit quantization with integer-only inference, trained with
the rounding simulated, is established~\cite{jacob2018}; recurrent cells can be quantized~\cite{he2016} or pruned~\cite{narang2017}, whole hidden units can be removed
during training by a penalty on groups of weights~\cite{wen2018iss}, pruning and
quantization combine~\cite{han2016}, also for recurrent speech models on dedicated hardware~\cite{han2017ese},
gated recurrent cells can be made small enough for microcontrollers~\cite{kusupati2018fastgrnn}, and
a small network can instead be trained to imitate a large one (distillation)~\cite{hinton2015}. These studies score accuracy once per input, which says little about a model whose
outputs are fed back to it. Post-training quantization has been adapted to diffusion models, which also run one network on its own output, but
their steps refine one sample rather than advance time~\cite{shang2023,li2023qdiffusion}. In reinforcement learning,
compression has targeted the policy (the controller), judged by task reward~\cite{krishnan2022,livne2020,
duisterhof2019}. Learned dynamics models already run inside embedded
model-predictive control~\cite{salzmann2023}.

\textbf{Compressed world models.} Three recent preprints quantize world models directly, and each answers a different
question from ours. Fu et al.~\cite{fu2026} quantize a visual transformer world model and track planning success.
Pavlova et al.~\cite{pavlova2026} choose bit widths per layer of forecasting models and summarize error growth along
a rollout as one fitted rate. QuantWAMs~\cite{zhou2026} quantizes vision-action world models and judges task
success. All three use post-training
quantization only and measure cost, if at all, on data-centre GPUs; Section~\ref{sec:intro} lists what none of them does. Ours is a small recurrent model of a legged robot's joint and body measurements, not images.

\textbf{Where the model would run.} Deployment runtimes include TorchScript~\cite{torchscript}, which runs a PyTorch
model as a graph without the Python interpreter, ONNX Runtime~\cite{onnxruntime}, and LiteRT, formerly TensorFlow
Lite~\cite{litert}, and ExecuTorch~\cite{executorch} for phones and embedded processors; we measure eager PyTorch and
TorchScript only. Whether 8-bit arithmetic pays off depends on the processor: across several hardware classes, int8
inference was faster on cores with an 8-bit dot-product instruction and slower on cores without
one~\cite{shin2026int8}. Our CPU has no such instruction, and eager int8 was slower than fp32 for one robot, yet
compiled int8 was faster at full width and width 192 and no faster at width 128, so the software path matters as
well; quantized recurrent networks have long run on phones~\cite{mcgraw2016}.

\section{Setup}\label{sec:setup}
\textbf{Model and data.} The model is RWM's recurrent dynamics model~\cite{li2025rwm}: gated recurrent units (GRUs,
a standard recurrent layer) of width 256 in two recurrent networks, one on the path that forecasts the state and one
auxiliary (it predicts foot contacts and episode termination, which do not feed the state forecast), followed by
linear layers; 1\,417\,789 parameters in all. The data are RWM's released recordings~\cite{li2025rwm}
of one quadruped, the ANYmal D, walking with one gait:
9\,999 steps in 10 episodes of
999 to 1\,000 steps, one step every
0.02~s. Each step holds a 45-value state (the
body's linear and angular velocity, the direction of gravity in the body frame, and the joints' positions, velocities
and torques), 12 action values, 8
foot and thigh contacts and a termination flag. The release does not say whether the data were recorded on the robot
or in simulation. We use the models trained on them in~\cite{singh2026rwmreproduction}: 25 models, from
5 folds (splits of the recorded episodes into training and held-out episodes) times
5 random seeds. The test set is that work's held-out protocol: 20
non-overlapping trajectories of 400 steps, 4 per fold, each
scored only by the models of the fold that never saw its episode. The model reads the first
32 steps as history and then forecasts 368 steps.

\textbf{Variants.} All are made after training, and their levels and widths were fixed before any was scored.
\emph{fp32}: the trained weights, the reference. \emph{8-bit dynamic quantization (int8)}: PyTorch's dynamic
quantization~\cite{pytorchquant} of every GRU and linear layer to 8-bit integer weights; inputs to each layer are
quantized on the fly at run time. \emph{16-bit storage (fp16)}: every weight rounded to 16-bit floating point and
back, which measures the cost of storing the model at half size, not of computing in 16-bit arithmetic. \emph{Unstructured
pruning}: 30\%, 50\%, 70\% or 90\% of the weights set to zero, the smallest in magnitude among all GRU and linear weights (one threshold across the
network; biases kept), without retraining. \emph{Structured pruning}: hidden units removed from every GRU
layer, from width 256 to width 192 or 128, keeping the units whose incoming and outgoing weights have the largest L2 norm;
scored without retraining and after a short fine-tuning on the fold's training episodes with the original training
loss and optimizer settings: 500 iterations against the original
2\,500, from the first seed of each fold, and for the replication from the second and third.

\textbf{Fair references for pruning.} Fine-tuning is extra training, which might improve a model whether or not it was
pruned. The \emph{control} is therefore the full-width model fine-tuned exactly like the narrow ones. The
\emph{scratch} models have widths 192 and 128 and are trained from random weights with the original recipe, for
2\,500 iterations (the original budget) and for
3\,000 (the pruned model's total of training and fine-tuning). Like the
fine-tuned models, they come from the same three seeds.

\textbf{Metrics.} The error $e(h)$ of a forecast at horizon $h$ is the relative L1 error averaged over forecast steps
up to $h$: at each step, the sum over state dimensions of the absolute error divided by the sum of the absolute true
values. The \emph{floor} predicts that nothing changes: it holds the last history state for every forecast step. For
variant $v$, with means over trajectories: the \emph{extra error} is $\Delta_v(h)=\overline{e_v-e_\mathrm{fp32}}$;
the \emph{relative degradation} is $D_v(h)=\Delta_v(h)/\overline{e_\mathrm{fp32}}$; the fp32 model's \emph{skill} is
its advantage over the floor, $S(h)=\overline{e_\mathrm{floor}-e_\mathrm{fp32}}$; and the \emph{skill retained} is
$K_v(h)=1-\Delta_v(h)/S(h)$. $K=1$ means nothing is lost and $K<0$ that the variant is worse than predicting no
change; we report $K$ as a percentage. $K^\mathrm{ctrl}$ is the same with the control in
place of the fp32 model. The \emph{per-step} versions use the error $r(k)$ of step $k$ alone in place of $e(h)$, so
$e(h)$ is the mean of $r(k)$ up to $h$ (exploratory). The unit of analysis is the trajectory: errors are averaged over a
fold's seeds within each trajectory, and 95\% intervals are percentiles of 20\,000 bootstrap re-draws of
whole trajectories with replacement~\cite{cameron2008,agarwal2021}. The trajectories come in pairs from 10 held-out episodes, so every pre-registered reading was also re-read with whole episodes re-drawn (exploratory, added after all results existed). No primary label changes; of all 40 labels, 2 secondary ones become NOT SETTLED, both pooled readings of Q4 at width 128 (Section~\ref{sec:pruning}).

\textbf{Pre-registration.} We committed four questions, their decision rules and the analysis code before the data
they concern existed: Q1 and Q2 before any compressed model was scored, Q3 and Q4 before any model of the fair
references was trained. \emph{Q1}: does int8 keep at least 90\% of the skill at 368
steps (a margin we chose as a judgement)? It reads KEEPS if the interval of $K$ lies entirely above
0.90, LOSES if entirely below, and NOT SETTLED otherwise. \emph{Q2}: does the damage compound? The
statistic $D(368)-D(1)$, computed on the same re-drawn trajectories, reads
GROWS if its interval lies above zero, SHRINKS if below, and NOT SETTLED otherwise. \emph{Q3}: does a fine-tuned narrow
model keep the control's skill at 368 steps? It reads NEARLY AS SKILLED if the lower end of the interval
of $K^\mathrm{ctrl}$ lies above 0.90, KEEPS MOST if above 0.50, LOSES MOST if the
upper end lies below 0.50, and NOT SETTLED otherwise. \emph{Q4}: does pruning and fine-tuning beat
training the narrow model from scratch? The paired difference $\overline{e_\mathrm{scratch}-e_\mathrm{pruned}}$ at
368 steps, for scratch models of 3\,000 iterations, reads PRUNED
BETTER if its interval lies above zero, SCRATCH BETTER if below, and NOT SETTLED otherwise. Secondary: fp16 for Q1 and
Q2; 100 steps for Q3 and Q4; scratch models of 2\,500
iterations for Q4. These use the first seed of each fold. We then replicated Q3 and Q4 on 2 more seeds
per fold with the same statistics and rules, registered before those models were trained: the \emph{replication}
(errors averaged over both seeds within each trajectory) is primary, the 3 seeds \emph{pooled}
secondary.
Everything else is exploratory. The pre-registrations with their commit dates, the analysis code and the result summaries are available from the author on request.

\textbf{Machine and timing.} A 2017 dual-core laptop CPU: an Intel Core i5-7360U at 2.30 GHz
(2 cores, 8 GiB of memory), macOS 13.7.8,
PyTorch 2.2.2 with its \texttt{x86} int8 kernels, mains power,
the laptop raised on a stand. A timed step is one pass of the model's own rollout loop without gradients,
auxiliary network included, either in \emph{eager} PyTorch called from Python or \emph{compiled}: one step as a
TorchScript graph, frozen (weights fixed as constants) and optimized for inference. All 6 compiled forms matched eager mode
within preset tolerances. Each model is timed as one representative model, the first seed of one fold;
the five-member ensemble, the released checkpoint and three other architectures trained in~\cite{singh2026rwmreproduction}, a
multilayer perceptron (MLP), a transformer and a recurrent state-space model (RSSM), are timed for comparison. Timing
ran in 4 rounds; in each, every (variant, setting) block ran once in random order, with
100 warm-up steps and then timed steps until at least
1\,000 steps and 20 seconds had passed
(20 steps for the largest batch). We report medians over rounds, with their range.
Timing began after an \emph{idle check}, processor activity and package power below preset thresholds for several
readings in a row (520~s of waiting); before each block, a \emph{cool-down} waited until the
die was at most 60\,$^\circ$C (for at most 90~s;
99\% of blocks got there). During timing the median processor frequency was
3\,507~MHz, above the nominal
2\,300~MHz (turbo); the die's median was
69\,$^\circ$C, its maximum
100\,$^\circ$C, and heat slowed the processor
(\emph{heat-limited}) in 0.6\% of the seconds
(0.0\% in one-thread blocks). macOS's one-minute load average is
no measure of idleness: during an earlier campaign's 3.0-hour wait it stayed near
1.8 while the cores were active
6\% of the time at
0.33~W. That hotter campaign serves only as a consistency check
(Section~\ref{sec:cost}). Energy is the package power the operating system estimates each second, minus an idle
baseline, times the block's duration, per step; it covers the whole processor. The baseline is the median power over
the idle check's qualifying readings (0.33~W); the mean over two
60-s idle windows (0.72~W) would change the energy by
at most 3.4\%.

\section{Results}
\subsection{Quantization against rollout length}
\begin{figure}[t]
\centering
\includegraphics[width=\columnwidth]{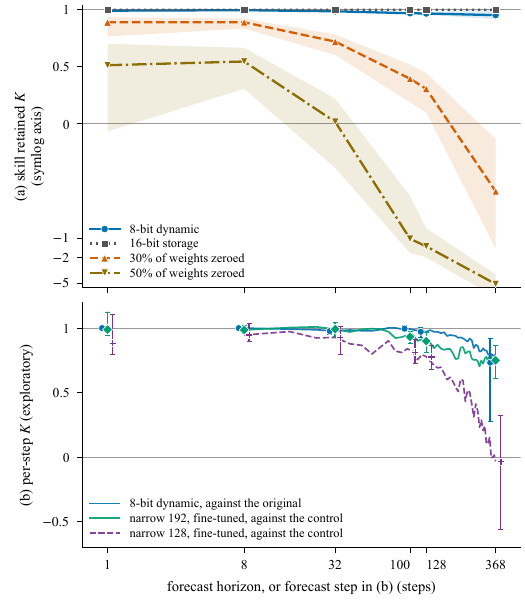}
\caption{(a) Skill retained $K$ against the original fp32 model, by forecast horizon (20 held-out
trajectories). Bands are 95\% intervals from re-drawing whole trajectories; the axis is logarithmic away from zero.
(b) Per-step $K$ every eighth step (exploratory): int8 against the original model, the fine-tuned narrow models (first
seed) against the equally fine-tuned control; bars are intervals at the six horizons. Per-step $K$ is
meaningful only where the reference's error at that step is below the floor's; at step 368, int8's is
undefined in 6 of 20\,000 re-draws. Pruning results are
exploratory.}
\label{fig:skill}
\end{figure}

\textbf{Q1 (pre-registered) reads KEEPS.} At 368 steps, int8 keeps
95.2\% of the fp32 model's skill (95\% interval 91.8\% to
100.9\%, 20 trajectories, no model excluded); the
whole interval lies above the 90\% margin, as does the interval with whole episodes re-drawn (91.4\% to 101.4\%). \textbf{Q2 (pre-registered) reads
NOT SETTLED.} The relative degradation, the extra error as a share of the fp32 error, rises from 0.8\% at
1 step to 5.9\% at 368 steps, but the
rise has a 95\% interval from $-$2\% to 13\% that includes zero: with 20 trajectories we cannot say whether the damage compounds. Even one step
ahead the damage is measurable but small: $K$ is 99.1\% (interval
97.5\% to 99.7\%; undefined in 1 of 20\,000 re-draws). Fig.~\ref{fig:skill}a shows $K$ at every horizon. Step by step (exploratory; Fig.~\ref{fig:skill}b), the per-step $K$
of int8 is 100\% at step 100 and
97\% at step 128, and falls to
73\% at step 368 (interval
28\% to 93\%), which suggests
that what int8 loses, it loses late in the rollout, where the cumulative $e(h)$ dilutes it. For fp16 (secondary), Q1 reads
KEEPS, with $K$ at 368 steps between 99.94\% and
100.05\%, and Q2 reads NOT SETTLED: its effect is negligible.

\subsection{Pruning, judged fairly}\label{sec:pruning}
Pruning results other than Q3 and Q4 are exploratory, except the fine-tuning of weight pruning, which a later study pre-registered~\cite{singh2026audit}.

\textbf{Without retraining, pruning fails.} With 30\% of the weights set to zero, $K$ is
89\% one step ahead and 89\% at
8 steps, just below our 90\% margin; at 368 steps it is
$-$59\% (interval $-$145\% to
$-$13\%): the pruned model forecasts worse than predicting no change
(Fig.~\ref{fig:skill}a). At 50\% pruning $K$ has fallen to 2\% by
32 steps, and at 70\% and 90\% pruning it is negative from 32 steps on. Removing
units without fine-tuning fails even one step ahead: $K$ is 5\% at width 192 and
$-$7\% at width 128 (upper interval ends 36\% and
14\%).

\textbf{With fine-tuning, weight pruning recovers.} A later pre-registered study~\cite{singh2026audit} fine-tuned the 30\%-pruned copies of the first three seeds of each fold (15 models) for 500 iterations, as the narrow models were but with the pruned weights held at zero, and scored them on the same 20 trajectories with its own error measure, the mean absolute error of the normalized state. At 100 steps, its primary horizon, fine-tuning raised the skill kept against the original model from 38\% to 102\% (gain 63.9 points, 97.5\% interval 54.4 to 76.0), and the fine-tuned copies kept 99.9\% of the skill of the equally fine-tuned control (99.5\% to 100.4\%): NEARLY AS SKILLED by Q3's rule. Secondary there, with 95\% intervals, they kept 99.4\% [97.9\%, 100.6\%] of the control's skill at 368 steps, and the 50\%-pruned copies 99.0\% [98.4\%, 99.7\%] at 100 steps.

\textbf{Fine-tuning alone can improve the model.} On the first seed, the control, fine-tuned without pruning, forecasts
better than the original: its $K$ against the original at 368 steps is
108\% [103\%, 120\%]
(in the replication, the interval does not rule out no improvement; Table~\ref{tab:prune}). Judged against the
original, the narrow models would be credited with part of this gain; Q3 judges them against the control.

\textbf{Q3 (pre-registered) reads KEEPS MOST at width 192 and NOT SETTLED at width 128,
on the first seed and in the replication} (Table~\ref{tab:prune}; pooled over the 3 seeds (secondary)
it reads the same); at 100 steps (secondary) the
narrow models keep more. Step by step (Fig.~\ref{fig:skill}b, first seed), the loss comes late: the per-step
$K^\mathrm{ctrl}$ at width 192 falls from 99\% at step
8 to 75\% at step 368, and at width 128
from 95\% to $-$3\%.

\textbf{Q4 (pre-registered) reads NOT SETTLED at width 192 and SCRATCH BETTER
at width 128 on the first seed, and NOT SETTLED at both widths in the replication}
(Table~\ref{tab:prune}). At width 128 the replication's difference has the first seed's sign, but its interval reaches
zero; pooled over the 3 seeds (secondary), it reads SCRATCH BETTER, though not with whole episodes re-drawn ($-$21.8\% to 0.2\%; exploratory), and
width 192 NOT SETTLED. The two
readings disagree; we do not choose between them. Among the secondaries, scratch is better at
100 steps at both widths in every seed set, and against scratch models of only
2\,500 iterations pruning is better at width 192 in the replication and pooled
(first seed: NOT SETTLED). Liu et al.~\cite{liu2019rethinking} found that training a small network
from scratch often matches or beats pruning a larger one and fine-tuning it. Our readings agree in part: at
368 steps no seed set finds pruning better than the 3\,000-iteration scratch models, and scratch is better at width 128 on the first seed and
pooled. In skill kept (exploratory; replication, 368 steps), scratch keeps
73.1\% and pruning 89.6\% of the
control's skill at width 192 (gap $-$16.5 points,
$-$42.7 to 0.7), and
57.8\% against 44.4\% at width 128
(13.4 points, $-$8.4 to
46.0).

\begin{table}[t]
\centering
\caption{Pruning against the fair references (20 trajectories; first seed and 368 steps unless
marked; (s): secondary). $K^\mathrm{ctrl}$: skill kept against the control. Scratch $-$ pruned: difference in error $e$ (percentage points), negative
when scratch is better. The last row is exploratory.}
\label{tab:prune}
\begingroup\scriptsize\setlength{\tabcolsep}{2.5pt}
\begin{tabular}{lcc}
\toprule
 & Width 192 & Width 128 \\
\midrule
Q3: $K^\mathrm{ctrl}$ & 84\% [77\%, 90\%] & 53\% [40\%, 65\%] \\
\quad label & KEEPS MOST & NOT SETTLED \\
\quad replication & 90\% [84\%, 94\%] & 44\% [4\%, 65\%] \\
\quad label & KEEPS MOST & NOT SETTLED \\
\quad 100 steps (s) & 98\% [95\%, 100\%] & 88\% [82\%, 95\%] \\
\quad label & NEARLY AS SKILLED & KEEPS MOST \\
\midrule
Q4: scratch $-$ pruned & 1.2\% [$-$6.4\%, 10.2\%] & $-$13.2\% [$-$21.2\%, $-$5.4\%] \\
\quad label & NOT SETTLED & SCRATCH BETTER \\
\quad replication & 10.6\% [$-$0.4\%, 25.2\%] & $-$8.6\% [$-$26.6\%, 5.1\%] \\
\quad label & NOT SETTLED & NOT SETTLED \\
\quad 100 steps (s) & SCRATCH BETTER & SCRATCH BETTER \\
\quad 2\,500 iterations (s) & NOT SETTLED & NOT SETTLED \\
\midrule
Control: $K$ vs.\ original & \multicolumn{2}{c}{108\% [103\%, 120\%]} \\
\quad replication & \multicolumn{2}{c}{102\% [99\%, 105\%]} \\
\bottomrule
\end{tabular}
\endgroup
\end{table}

\subsection{Cost on a laptop CPU}\label{sec:cost}
\begin{table*}[t]
\centering
\caption{Cost profile on a 2017 dual-core laptop CPU (exploratory; medians over 4 rounds of the
cooled campaign, Section~\ref{sec:setup}). Step: one forecast step for one robot on one thread, with the
range of the round medians. Robot-steps/s: throughput on 2 threads. Policy
update: 8\,192 robots for 24 steps at the throughput of the
largest batch. Rollout: history plus 368 forecast steps for one robot. Peak memory: of the
process that measured the variant, interpreter and libraries included. Energy: estimated processor-package energy per
one-robot step above idle. Compiled: TorchScript. The narrow models are fine-tuned; their int8 versions are timed but
not scored for accuracy. MLP, transformer and RSSM are other architectures, timed only; the released checkpoint (not shown) takes
1807~$\mu$s per step, like the ensemble. 1 MiB = $2^{20}$ bytes.}
\label{tab:cost}
\begingroup\scriptsize\setlength{\tabcolsep}{3pt}
\begin{tabular}{lrrrrrrrrr}
\toprule
Variant & \multicolumn{1}{c}{Step, one robot ($\mu$s)} & \multicolumn{2}{c}{Robot-steps/s, batch of} & Policy & Rollout & Peak mem. & Zip size & Non-zero & Energy/step \\
 & median [range] & 256 & 8\,192 & update (s) & (ms) & (MiB) & (MiB) & parameters$^a$ & (mJ) \\
\midrule
Model, fp32 & 953 [943, 956] & 35244 & 32198 & 6.11 & 360 & 243 & 5.02 & 1\,417\,789 & 12.7 \\
Model, int8 & 1279 [1271, 1283] & 36524 & 36621 & 5.37 & 471 & 246 & 1.16 & 1\,381\,290 & 15.7 \\
\quad compiled, fp32 & 672 [665, 676] & 38873 & 34484 & 5.70 & 255 & 250 & 5.02 & 1\,417\,789 & 9.61 \\
\quad compiled, int8 & 501 [492, 516] & 44958 & 36752 & 5.35 & 188 & 254 & 1.16 & 1\,381\,290 & 6.28 \\
Narrow 192, fp32 & 796 [794, 798] & 49778 & 47301 & 4.16 & 299 & 225 & 2.99 & 845\,501 & 10.8 \\
Narrow 192, int8 & 1236 [1223, 1307] & 49092 & 49398 & 3.98 & 468 & 227 & 0.70 & 825\,987 & 14.1 \\
\quad compiled, fp32 & 537 [530, 540] & 56074 & 51277 & 3.83 & 204 & 239 & 2.99 & 845\,501 & 7.53 \\
\quad compiled, int8 & 454 [438, 460] & 65386 & 54515 & 3.61 & 171 & 241 & 0.70 & 825\,987 & 5.23 \\
Narrow 128, fp32 & 714 [707, 715] & 67730 & 73420 & 2.68 & 272 & 208 & 1.49 & 420\,669 & 8.36 \\
Narrow 128, int8 & 1184 [1178, 1185] & 60430 & 74028 & 2.66 & 449 & 210 & 0.37 & 413\,491 & 13.1 \\
\quad compiled, fp32 & 439 [434, 442] & 78693 & 83240 & 2.36 & 164 & 225 & 1.49 & 420\,669 & 4.99 \\
\quad compiled, int8 & 440 [438, 443] & 86318 & 86529 & 2.27 & 165 & 228 & 0.37 & 413\,491 & 4.92 \\
Ensemble of five, fp32 & 1816 [1805, 1821] & 19064 & 20120 & 9.77 & 686 & 246 & 7.09 & 1\,995\,569 & 24.0 \\
Ensemble of five, int8 & 3796 [3771, 3810] & 17626 & 21983 & 8.94 & 1416 & 250 & 1.61 & 1\,887\,767 & 41.9 \\
MLP, fp32 & 231 [229, 233] & 91596 & 89792 & 2.19 & 86.3 & 180 & 2.16 & 610\,484 & 3.16 \\
MLP, int8 & 515 [512, 516] & 95535 & 103903 & 1.89 & 192 & 182 & 0.44 & 586\,035 & 5.88 \\
Transformer, fp32 & 823 [821, 825] & 5604 & 3950 & 49.8 & 308 & 224 & 0.47 & 132\,148 & 9.32 \\
Transformer, int8 & \multicolumn{9}{l}{could not be built} \\
RSSM, fp32 & 918 [914, 920] & 17549 & 16387 & 12.0 & 373 & 214 & 11.22 & 3\,180\,468 & 14.1 \\
RSSM, int8 & 1003 [995, 1004] & 19136 & 17783 & 11.1 & 404 & 220 & 2.55 & 3\,102\,891 & 14.5 \\
\bottomrule
\end{tabular}
\\[2pt]
\parbox{\textwidth}{$^a$ Rounding to 8 or 16 bits sets the smallest weights to zero, which lowers the non-zero count.}
\endgroup
\end{table*}

\begin{figure}[t]
\centering
\includegraphics[width=\columnwidth]{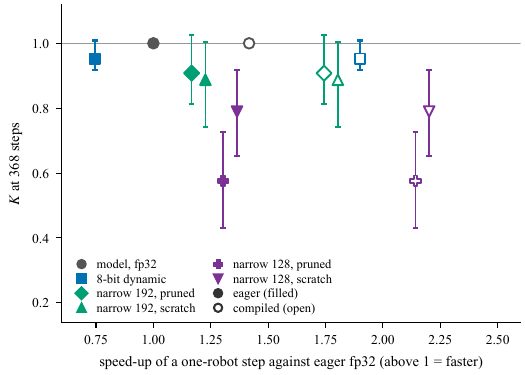}
\caption{The trade-off on the 2017 laptop CPU (exploratory). Horizontal: speed-up of a one-robot, one-thread step over
the eager fp32 model, from the cooled campaign. Vertical: $K$ at 368 steps against the original fp32
model, first seed, with 95\% intervals; this
reference also credits the fine-tuned models with fine-tuning's own gain (Section~\ref{sec:pruning}).
Filled markers: eager; open: compiled (same accuracy); scratch models sit at the speed of the pruned model of their
width. Timed models are one representative model; $K$ pools the 20 trajectories of all 5 folds.}
\label{fig:tradeoff}
\end{figure}

All cost results are exploratory and come from the cooled campaign (Section~\ref{sec:setup}; Table~\ref{tab:cost}).
In the earlier campaign, on a hotter machine (die median 84\,$^\circ$C
against 69\,$^\circ$C), one-thread int8/fp32 ratios differ from these by at
most 9.4\% and one-thread step times by at most 9.5\%.

\textbf{The runtime decides whether int8 pays.} In eager PyTorch, an int8 step for one robot on one thread takes
1.34 times as long as an fp32 step (1.33 to
1.36 across rounds), 1.55 and
1.66 times at widths 192 and 128, 2.09 for the ensemble,
2.23 for the MLP and 1.09 for the RSSM (the transformer
could not be quantized). Compilation speeds up every model we
compiled, and int8 most: the model's step by 1.42 times in fp32 and
2.55 times in int8. A compiled int8 step therefore takes
0.75 times as long as a compiled fp32 one (0.73
to 0.78), and 0.85 times at width 192, but at
width 128 it is no faster (1.00, 0.99 to
1.02). The compiled int8 model is 1.90
times as fast as the eager fp32 model. For the full-width model, even the fastest eager int8 round was slower than the
slowest eager fp32 round, and the slowest compiled int8 round faster than the fastest compiled fp32 round.

\textbf{Where the time goes.} A profile of the one-robot step, made before the cooled campaign and without its idle check, shows eager int8
spending less of its time in matrix products and recurrent cells than fp32
(32\% against 57\%) and more outside any
operator the profiler records; compiled, the shares move back toward the arithmetic. The profiler recorded no separate
time for quantizing, and we did not establish why eager int8 spends more time outside it.

\textbf{Many robots at once.} For batches on 2 threads, int8 gains little:
at a batch of 256 its throughput is 1.04 times that
of fp32 in eager mode and 1.16 times compiled, and at
8\,192 robots, the number RWM imagines in parallel, 1.14 and
1.07. Two-thread blocks are noisy (a two-thread int8/fp32 ratio varied by up to
31.3\% between rounds), so these gains may be noise. Each policy update in RWM's released
configuration imagines 8\,192 robots for 24
steps~\cite{li2025rwm}: 6.11 s with the eager fp32 model and
3.83 s with the fine-tuned model of width 192 compiled in fp32 (Q3:
KEEPS MOST), or 0.85 and 0.53 hours of imagination
alone for a training run's 500 updates.

\textbf{Narrower models, size, memory and energy.} The fine-tuned narrow models are faster: against the eager fp32
model, by 1.20 and 1.33 times at widths 192 and 128 in
eager fp32, and by 1.77 and 2.17 times compiled
(Fig.~\ref{fig:tradeoff}). int8 shrinks the zip-compressed file to 23\% of the
fp32 file (5.02 to 1.16 MiB) and fp16 storage halves it
(2.49 MiB); setting 30\% and 90\% of the weights to zero shrinks it to
3.79 and 0.70 MiB, because zip compresses runs of
zeros. Peak memory barely moves (243 against 246 MiB): the
weights are a small part of it. Energy per step follows time (power above idle was much the same for every variant):
12.7 mJ in eager fp32, 15.7 in
eager int8 and 6.28 compiled in int8. Every form runs a full rollout far faster than real time (each step is
0.02~s of motion).

\textbf{The ensemble's ranking survives int8} (exploratory). RWM-U trusts a forecast by the spread between ensemble
members~\cite{li2025rwmu}; here they are five output heads on one shared network. Over 20 trajectories and 3 seeds per fold, int8 changes the Spearman rank correlation
between spread and error, 0.785 in fp32 at 8 steps, by
$-$0.0065 [$-$0.015, $-$0.00079], and at
100 steps by $-$0.0039 [$-$0.0076,
$-$0.0013].

\section{Discussion and Limitations}\label{sec:limits}
\textbf{What compression is safe here.} Storing the weights at 16-bit precision costs negligible accuracy and halves the
file. 8-bit dynamic quantization keeps at least 90\% of the skill at 368 steps
(pre-registered) and shrinks the file to 23\% of its size; whether it also
saves time depends on the runtime and the width: on this CPU it slows an eager step, speeds a compiled full-width one
and leaves a compiled one at width 128 unchanged. Setting weights to zero without retraining is not safe even
at 30\% pruning, and it is the clearest case where a one-step test misleads: the pruned model keeps most of the skill
8 steps ahead and forecasts worse than doing nothing by the end of the rollout; a short fine-tuning with the zeros held restores the skill (Section~\ref{sec:pruning}). Pruning to
width 192 keeps most of the control's skill (Q3), but it is no reliable way to a better small model: at
368 steps no seed set finds it better than scratch models given its total training, and at width 128
the first seed and the pooled seeds find scratch better (the replication does not settle it, and the pooled reading does not survive re-drawing whole episodes), in line with Liu et al.~\cite{liu2019rethinking}.

\textbf{Limitations.} The study covers one robot, one gait and one data set, and trains no controller: we measure the
simulator, not control quality. The 20 held-out trajectories, two from each of 10 episodes, bound every long-horizon claim; Q2 is
not settled for that reason, and because $e(h)$ averages all steps up to $h$, it dilutes late growth of the error,
which only the exploratory per-step error shows. Across three seeds per fold, each Q3 and Q4 difference keeps its sign
but varies in size ($K^\mathrm{ctrl}$ at width 128 from 34\% to
55\%), so one seed's label can fail to replicate, as Q4's did at width 128. Weight
pruning was fine-tuned only in the later study~\cite{singh2026audit}, on 15 of the 25 models and with that study's error measure; the transformer's
int8 version could not be built, and the narrow int8 models were timed but not scored. Timing covers one cooled,
idle-checked laptop CPU, one PyTorch version and its x86 int8 kernels, and the cooling did not keep every block out of
thermal limits: the die reached 100\,$^\circ$C, macOS reported Heavy
thermal pressure in 0.4\% of the timed seconds, and its CPU
thermal level was above zero at the end of 3 of
4 rounds. We measured eager PyTorch and TorchScript only, on no ARM board (where
PyTorch uses another int8 engine), and dynamic quantization only, not static or quantization-aware training. The energy
figures are rough estimates of whole-processor power.

\section{Conclusion}
For a recurrent robot simulator, 8-bit dynamic quantization keeps most of the skill at 368 steps, and
the exploratory per-step error suggests that it loses what it loses mainly late in the rollout; whether its damage grows with the horizon is not settled. Setting 30\% of the
weights to zero without retraining comes close to our margin a few steps ahead and is worse than predicting no change by
368 steps; a short fine-tuning with the zeros held restores its skill~\cite{singh2026audit}. Judged against a model given the same fine-tuning, pruning keeps most of the skill at
width 192 on the first seed and in a pre-registered replication on two more; a narrow model trained from scratch
is found better only at width 128, on the first seed and on the 3 seeds pooled (secondary, and not with whole episodes re-drawn); the
replication does not settle it. On a laptop CPU, whether int8 is faster depends on the runtime: slower in eager PyTorch, faster
compiled with TorchScript at full width.
Compression studies of learned simulators should score every horizon of the rollout, compare pruning with fair
references, and measure cost in the runtime and on the processor that will run the model.

\IEEEtriggeratref{26}
\bibliographystyle{IEEEtran}
\bibliography{refs}
\end{document}